\documentclass[11pt,letterpaper]{article}
\usepackage[margin=1in,headheight=15pt]{geometry}
\usepackage[T1]{fontenc}
\usepackage{lmodern,amsmath,amssymb,booktabs,microtype,graphicx}
\usepackage{tikz,fancyhdr,caption}
\usetikzlibrary{arrows.meta,positioning}
\definecolor{teal}{HTML}{185560}
\definecolor{ink}{HTML}{182433}
\usepackage[colorlinks=true,linkcolor=teal,citecolor=teal,urlcolor=teal]{hyperref}
\hypersetup{pdftitle={Label-Efficient Driver Behavior Assessment through Self-Supervised Multiscale Learning from Smartphone Inertial Signals}}
\newcommand{\R}{\mathbb R}
\newcommand{\papertitle}{Label-Efficient Driver Behavior Assessment\\[3pt]through Self-Supervised Multiscale Learning\\[3pt]from Smartphone Inertial Signals}
\hypersetup{pdfauthor={Mohammad Mahdi Bejani}}
\newcommand{\authorblock}{\textbf{Mohammad Mahdi Bejani}\\[3pt]
\small Assistant Professor\\
\small Department of Mathematics and Computer Science\\
\small Amirkabir University of Technology}
\title{\vspace{-2em}\hrule height 1.5pt\vspace{11pt}\Large\bfseries\papertitle\par\vspace{11pt}\hrule height 1pt}
\author{\authorblock}
\date{\small\textsc{Preprint}}
\begin{document}
\maketitle
\begin{abstract}
Expert assessment of driving behavior requires contextual review, whereas smartphone inertial signals can be collected without trip-level ratings. We propose a two-stage framework for learning from this imbalance. A Transformer first predicts multiscale wavelet coefficients of masked accelerometer and gyroscope segments. We then discard the decoder and adapt the encoder to expert-rated trips. We compare frozen features and full fine-tuning across five annotation budgets. On a synthetic amplitude estimation task with ten training labels, wavelet pretraining yielded a mean absolute error of 25.99, compared with 26.10 for supervised training from scratch and 25.58 for raw reconstruction under matched update counts. The direction of the advantage over training from scratch varied across budgets and seeds. We specify a driver-disjoint evaluation to test whether pretraining reduces the number of human ratings needed for driving assessment.
\end{abstract}
\noindent\textbf{Keywords}\quad self-supervised learning, driver behavior, inertial sensing, representation learning, wavelets
\section{Introduction}
Suppose an assessment team can review only a small fraction of a fleet's recordings. A fully supervised model can learn from the reviewed trips. The remaining trips still contain patterns of acceleration, rotation and recovery that recur across drivers. Can those patterns teach a model enough about vehicle motion to reduce the number of expert assessments it needs?

\begin{figure}[htbp]\centering
\begin{tikzpicture}[x=1cm,y=1cm,n/.style={draw=teal,fill=teal!4,rounded corners=2pt,align=center,font=\small,minimum height=1.02cm,text width=2.86cm},a/.style={-{Stealth},thick,draw=ink}]
\foreach \x/\name/\lab in {0/u/Unrated windows,3.8/m/Sensor masking,7.6/e/Encoder,11.4/d/Wavelet decoder}
\node[n] (\name) at (\x,1.9) {\lab};
\foreach \x/\name/\lab in {0/l/Rated trips,3.8/w/Complete windows,7.6/f/Transferred encoder,11.4/h/Pool and score}
\node[n] (\name) at (\x,0) {\lab};
\foreach \i/\j in {u/m,m/e,e/d,l/w,w/f,f/h}\draw[a] (\i)--(\j);
\draw[a,dashed] (e)--node[right,font=\footnotesize]{copy weights}(f);
\end{tikzpicture}\par
\caption{The encoder transfers from unrated recordings to rated trips. The decoder is used only during self-supervised pretraining.}\label{fig:transfer}
\end{figure}
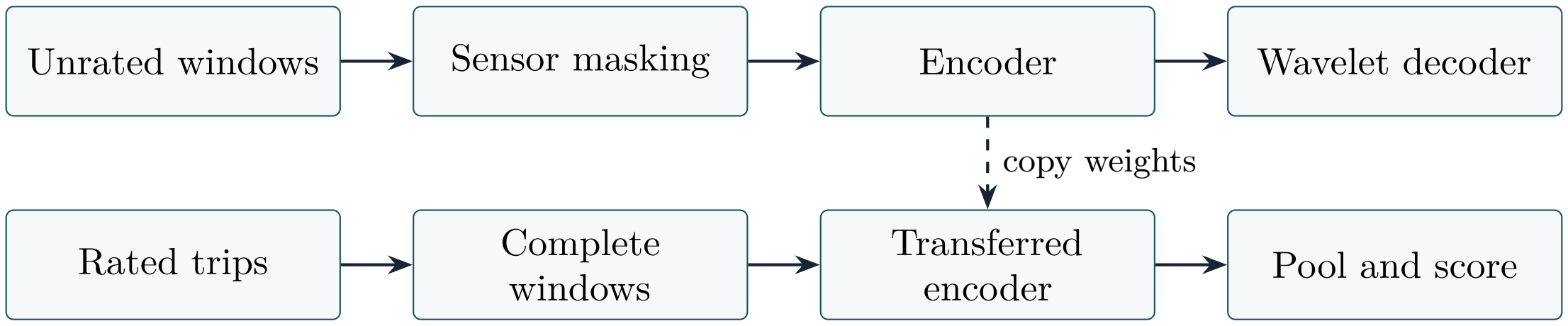

Figure~\ref{fig:transfer} outlines the two stages. First, the model learns to infer a missing segment using its temporal neighbors and, in some cases, the other sensor. A multiscale prediction target allows the training objective to distinguish short transients from sustained changes. Second, an expert-rated subset defines which features matter for the assessment. Pretraining never assigns a good or bad driving label.

The distinction matters in practice. A sharp deceleration might be a well-executed response to a pedestrian. A smooth signal might come from an empty road. A phone observes motion and offers only partial evidence about the decision behind it. The target rubric must acknowledge these limits.

\textbf{Contributions.} We specify a self-supervised pretext task for paired inertial streams, a transferable encoder that can be used without the decoder, and an evaluation that measures annotation savings against raw pretraining and supervised learning. Our primary question concerns the usefulness of the learned features on new drivers. Reconstruction error is a training diagnostic.

\section{Problem definition}
Let $\mathcal D_u=\{X_i\}_{i=1}^{N}$ denote unlabeled windows and $\mathcal D_l=\{(B_j,y_j)\}_{j=1}^{M}$ a collection of rated trips. A window $X\in\R^{6\times T}$ contains synchronized acceleration and angular velocity. A trip $B_j=(X_{j1},\ldots,X_{jm_j})$ has one expert rating $y_j$. The annotation budget counts trips. The number of windows may differ by trip.

We first estimate encoder parameters $\theta^\star$ and decoder parameters $\phi^\star$ from $\mathcal D_u$. Given $k$ rated training trips, we adapt an assessment head and optionally the encoder. On new drivers we measure
\[
 R(k)=\mathbb E_{(B,y),\,S_k}\left[|h_{S_k}(B)-y|\right],
\]
where $S_k$ is a sample of $k$ training trips and $h_{S_k}$ includes the adaptation procedure. A smaller $R(k)$ at low $k$ supports the data-efficiency hypothesis. For a prespecified acceptable error $\tau$, a second endpoint is the first tested budget reaching $\tau$. If no budget reaches it, the required count is unresolved.

\section{Related work}
\label{sec:related}

\subsection{What can a smartphone tell us about a driver?}

An inertial trace records how the phone moved. Interpreting that trace as an assessment of the driver requires two additional judgments. The first concerns which motion came from the vehicle. The second concerns what the driver could reasonably have done in the circumstances. Wahlstr\"om et al.~\cite{wahlstrom} describe how phone mobility complicates vehicle telematics, including tasks as different as driver classification and road monitoring. The same accelerometer can therefore carry information about a driver, a vehicle and the road surface. An encoder that preserves all three may reconstruct a trip accurately while relying on the wrong cues for assessment.

Studies of driving style illustrate how the choice of reference label changes the problem. UAH-DriveSet~\cite{romera2016uah} contains recordings of normal, aggressive and drowsy driving on different road types. Driessen et al.~\cite{driessen} studied acceleration and GPS measurements from experienced examiners portraying driving-test candidates with different styles. Such designs provide interpretable contrasts under controlled instructions. In a naturalistic trip, however, several styles and circumstances can occur within a single recording. The target in our proposed study is the judgment an expert assigns after reviewing that trip under a specified rubric.

Driving risk has a separate literature. Moosavi and Ramnath~\cite{moosavi} incorporate context such as road type and daylight into a representation of driving style for risk prediction. Lee et al.~\cite{lee} construct a trip-level index from the frequency of behavioral patterns and their severity relative to a portfolio. A driver may receive a poor smoothness rating on a trip with little exposure to hazardous traffic. Conversely, a high-exposure trip may contain careful driving. An experiment on expert ratings can establish agreement with the rubric. Establishing incident risk would require an outcome, an exposure measure and a prediction horizon.

\subsection{Learning from driving records with limited supervision}

Table~\ref{tab:literature} summarizes the closest precedents. Li et al.~\cite{li} use a semi-supervised recurrent model to detect maneuvers from smartphone sensors. Deng et al.~\cite{deng} use augmented inertial measurements to learn contrastive representations for maneuver recognition. Tsoutsanis et al.~\cite{corner} study self-supervised detection of harsh cornering using smartphone data. These studies motivate exploiting unlabeled motion, while highlighting a distinction between the unit that is observed and the unit that is assessed. A corner is a local event. Its contribution to an overall rating depends on how often it occurs and how an expert interprets it.

A particularly close comparison is the multimodal driving-style framework of Boboc et al.~\cite{boboc}. The authors pretrain a one-dimensional convolutional encoder with a contrastive loss and report classification performance using 20\% of the labeled data. This establishes a direct precedent for evaluating self-supervised driving representations under a restricted label budget. The question we pursue is how the error of a continuous trip assessment changes as the number of independently reviewed trips increases. A percentage of labeled examples in a classification benchmark cannot be converted into a number of expert reviews without knowing how those examples were produced.

Vehicle embeddings also differ in what they preserve. Drive2Vec~\cite{drive2vec} learns a compact state from vehicle-bus signals by predicting short-term sensor readings and longer-term averages. Leonard~\cite{leonard} studies embeddings of accelerometer segments for indexing and analyzing telematics records. Driver2vec~\cite{driver2vec} explicitly learns to distinguish drivers from short sensor sequences. This last result has a practical implication for assessment. When each driver receives a narrow range of scores, recognizing the person can be enough to approximate their average rating. Reserving entire drivers before pretraining tests how much the representation transfers beyond that association.

\begin{table}[htbp]
\centering\small
\caption{Selected precedents organized by the evidence they provide. The final row describes the planned driving study. The synthetic pilot does not supply expert ratings.}
\label{tab:literature}
\renewcommand{\arraystretch}{1.16}
\begin{tabular}{@{}p{3.55cm}p{5.05cm}p{6.0cm}@{}}
\toprule
Study & Learning signal or data & Evaluation question\\
\midrule
Driessen et al.~\cite{driessen} & Acceleration and GPS under instructed styles & Can measurements distinguish portrayed driving styles?\\
Drive2Vec~\cite{drive2vec} & Predictions at multiple time horizons & Which aspects of vehicle state survive compression?\\
Deng et al.~\cite{deng} & Contrastive views of IMU sequences & Can features identify maneuvers?\\
Boboc et al.~\cite{boboc} & Contrastive vehicular sensor learning & How well does a style classifier perform with limited labels?\\
LIMU-BERT~\cite{xu2021limubert} & Masked inertial measurements & Do features transfer to other sensing tasks?\\
MMR~\cite{mmr} and WaveFM~\cite{wavefm} & Masked wavelet coefficients & Can multiscale prediction support transfer across tasks?\\
Proposed study & Masked smartphone signals followed by expert trip scores & How many reviewed trips are needed to reach a target error on new drivers?\\
\bottomrule
\end{tabular}
\end{table}

\subsection{Which pretraining task should produce useful features?}

Work on wearable sensing provides a useful analogue because repeated measurements from a small number of people can generate many more windows than independent labels. LIMU-BERT~\cite{xu2021limubert} adapts masked prediction to inertial measurements. Yuan et al.~\cite{yuan} use more than 700,000 person-days of wrist-worn accelerometry to study transfer to human activity recognition. Haresamudram et al.~\cite{haresamudram} compare seven self-supervised methods across source and target conditions, dataset characteristics and properties of the feature space. Together, these studies motivate varying the diversity of the source corpus alongside its duration. An extra hundred hours from one commute and a hundred hours across unfamiliar drivers, vehicles and routes offer different evidence about transfer.

Contrastive methods define which changes to a signal should leave its representation similar. TS2Vec~\cite{ts2vec} contrasts contextual views of a time series at multiple resolutions. TF-C~\cite{tfc} encourages agreement between temporal and frequency representations. For driving assessment, the choice of positive views makes an implicit statement about the rating. Rotating both sensors together may simulate a change of phone orientation. Multiplying acceleration by a large factor, however, can change the very intensity an assessor is asked to judge. A fair contrastive baseline should document the transformations and test whether they preserve the relevant judgments.

Masked modeling defines the information the encoder must infer from context. Zerveas et al.~\cite{zerveas2021transformer} study reconstruction of masked multivariate sequences with Transformers. PatchTST~\cite{patchtst} represents contiguous subsequences as tokens and shares a channel-independent encoder across series. Our tokens group three axes from the same sensor so that the model can attend across sensors at a common time. CroSSL~\cite{crossl} explores cross-modal learning through latent masking, including accelerometers and gyroscopes. We instead vary the availability of the raw sensor groups. When both groups disappear, prediction relies on the surrounding motion. When only the gyroscope disappears, the accelerometer may still constrain the missing rotation. Comparing these cases tests the additional value of simultaneous observations.

\subsection{Multiscale targets and the role of wavelets}

A model can learn temporal structure at several scales by changing the prediction horizon, the representation, or the target. Drive2Vec varies the horizon~\cite{drive2vec}, whereas TS2Vec applies contrastive learning at multiple resolutions~\cite{ts2vec}. Wavelet analysis~\cite{mallat1989theory} makes the scales explicit in the target. This permits an experiment in which the observations and their missing intervals stay fixed while the penalty on each band changes.

Thukral et al.~\cite{mmr} reconstruct masked wavelet coefficients of wearable photoplethysmography signals. Park et al.~\cite{wavefm} use wavelet coefficient streams and signal reconstruction for time-series pretraining. These precedents establish that multiscale coefficient prediction is already a pretraining strategy. The design choice here is to hide complete patches of phone motion and predict their local coefficients from the available sensor and temporal context. This keeps the hidden samples identical for the raw and wavelet tasks. It also limits the longest local target to a single patch. Evidence for longer maneuver structure must therefore come from a transfer test that requires information across patches.

The distinction affects the interpretation of a positive result. Improvement over a supervised model could be explained by access to unrated trips. Improvement over an otherwise matched raw decoder would support the choice of target. A comparison between equal and attenuated band weights is needed to attribute any additional improvement to the proposed scale preference. 

\subsection{From windows to expert ratings and annotation cost}

When a trip has one label, the mapping from windows to an assessment is part of the statistical problem. Deep Sets~\cite{deepsets} formalizes prediction from unordered collections, and attention-based multiple-instance learning~\cite{ilse2018attention} learns how much individual instances contribute to a bag representation. Mean pooling in our model gives every equal-duration window the same influence and discards their order after encoding. Two trips with the same window embeddings in different orders receive identical predictions. This is a plausible assumption for average smoothness. A rubric that rewards recovery after an error would require an order-sensitive trip model.

Evaluation must preserve the independence of the units being compared. Dehghani et al.~\cite{dehghani} examine subject-based validation in activity recognition with overlapping and nonoverlapping windows. The analogous split for our study holds out the driver, including their unrated recordings. We count each trip review once, track validation reviews separately and compare models on the same nested subsets of training trips. If review time varies substantially, the same analysis should be repeated against minutes of expert work. The practical test is whether pretraining reduces the review time needed to reach a specified error on new drivers.

\section{Stage one. Learning from unlabeled motion}
\subsection{Windows and sensor tokens}
For the intended acquisition protocol we use 100 Hz recordings and $T=2048$ samples per window. Calibrate a known mount or estimate the vehicle frame separately, synchronize the streams and flag phone handling. We use a nonoverlapping grid. Estimate each channel's mean and standard deviation from the unlabeled training corpus and keep those statistics fixed during transfer. Using a common scale across windows preserves amplitude differences that per-window normalization could remove.

Each 64-sample patch produces two tokens, one per three-axis sensor. A shared linear projection maps 192 scalars to width $d$. A learned embedding identifies the sensor and temporal position. The reference model has two four-head Transformer layers with $d=64$. We mask hidden keys and values, replace hidden states with a learned vector before decoding, and use one decoder layer. The decoder predicts 192 coefficients per sensor token.

\subsection{Two ways to create missing information}
A span starts at a randomly selected visible token and extends for two to five patches, clipped at the right boundary. With probability 0.7 we hide both sensors in the interval. This task asks what motion plausibly connects the neighboring observations. Otherwise we hide only the selected sensor, allowing the other stream to provide information about the same maneuver. Overlaps can merge spans. Sampling stops at 60\% or greater coverage, with a safeguard that exposes the first patch if the entire window was hidden.

\subsection{Direct prediction at multiple scales}
For each axis of a clean patch, apply six levels of orthonormal Haar analysis~\cite{mallat1989theory}. The detail bands $D_1,\ldots,D_6$ and approximation $A_6$ have lengths $(32,16,8,4,2,1,1)$. Every target depends only on the samples of its own patch. The coarsest coefficient summarizes 0.64 seconds. Longer dependencies must be learned across tokens. We use Haar to avoid drawing a target from the neighboring visible patch.

Let $\mathcal M$ denote hidden axis--patch pairs, $b$ a band of length $n_b$, and $\tilde c_{ib}$ the clean coefficients centered and scaled using the source statistics of that axis and band. Floor the standard deviation at 0.1. The pretext loss is
\[
\mathcal L_u=\frac{1}{|\mathcal M|\sum_b\lambda_b}
\sum_{i\in\mathcal M}\sum_b\frac{\lambda_b}{n_b}
\|\hat c_{ib}-\tilde c_{ib}\|_2^2.
\]
We set $\lambda=(0.25,0.25,1,1,1,1,1)$ as a testable prior. Road vibration may dominate fine scales, but abrupt maneuvers may also contain useful high-frequency energy. Equal band weights and raw reconstruction are essential controls.

\section{Stage two. Adapting the feature extractor}
An expert might assign one rating after reviewing an entire trip. Copying that rating to every short window would treat an uneventful stretch and a difficult junction as equally informative. We place the supervised loss at the level where the rating was obtained.

Let $F_\theta(X)$ denote the sequence of unmasked encoder states. We form a window vector $z_{jt}$ by averaging all its token states. The trip representation and prediction are
\[
  \bar z_j=\frac{1}{m_j}\sum_{t=1}^{m_j}z_{jt},\qquad
  \hat y_j=l+(u-l)\,\sigma(w^\top\bar z_j+b).
\]
Here $[l,u]$ denotes the rubric range, fixed before examining test scores. We use 0--100 as an illustrative scale. The mean is suitable for assessments of typical motion quality. If a single event dominates the rating, compare attention pooling~\cite{ilse2018attention} or upper quantiles on the validation drivers. For window-level annotations use one window per labeled example.

\subsection{Adaptation with few ratings}
Normalize the error by the fixed scale range, $r_j=(\hat y_j-y_j)/(u-l)$. Fit the assessment model using
\[
 \mathcal L_l=\frac{1}{k}\sum_{j=1}^k
 \begin{cases}
 r_j^2/(2\beta), & |r_j|<\beta,\\
 |r_j|-\beta/2, & \text{otherwise},
 \end{cases}\qquad \beta=0.1.
\]
We compare three levels of adaptation. A frozen probe fits only the linear readout with its fixed sigmoid link. Partial adaptation also updates the final Transformer block and output normalization. Full adaptation updates the complete encoder. A frozen random encoder controls for information available from the tokenization and random projection alone.

\subsection{What would useful features look like?}
If the frozen probe consistently improves, an assessment signal is more accessible from the pretrained representation. If only full adaptation improves, the evidence supports an initialization benefit. If both raw and wavelet pretraining help equally, the evidence supports using unlabeled recordings while leaving the case for scale weighting unresolved.

A useful check is to compare the same maneuver on different road surfaces and different maneuvers on the same road. Measure embedding distances within these matched sets and fit separate probes for device and road identity. Encoding context is compatible with useful transfer. The concern is a deterioration of assessment accuracy when that context changes.

\section{Proposed evaluation on real driving recordings}
\subsection{Collect the labels that define the task}
Start with a rubric that experts can apply consistently. For a motion-quality study, one example is smoothness of braking, steering transitions and recovery under the observed circumstances. Specify low, middle and high reference examples. Allow an unrateable category for missing context. Obtain independent ratings on a common subset, quantify agreement and record review time. An inertial score cannot by itself determine fault or the probability of a future incident.

Collect unrated recordings independently of the annotation queue. Keep pseudonymous identities for driver, vehicle, device and route so that the split can be audited. Reserve test drivers before pretraining. Fit preprocessing and pretraining statistics without validation or test drivers. The reference code accepts distinct source and target archives and rejects shared trip IDs and source exposure to held-out drivers.

\subsection{Measure label efficiency}
For each outer split, choose a fixed validation cohort and a nested sequence of training sets at 1, 5, 10, 25 and 100\% of eligible rated trips. Use the same trips across methods and log the realized counts. For a small corpus report exact budgets. Count validation labels separately and include them in any total cost comparison.

\begin{table}[htbp]\centering\small
\caption{Planned comparisons for the real driving study.}\label{tab:plan}
\begin{tabular}{@{}p{4.0cm}p{10.5cm}@{}}
\toprule
Comparison & Scientific question\\
\midrule
Training median and motion statistics & Can simple predictors explain the scores?\\
Supervised training from scratch & Does unlabeled pretraining reduce the number of ratings needed?\\
Raw masked reconstruction & Does multiscale prediction improve transfer?\\
Equal band weights & Does the proposed fine-scale attenuation help?\\
Both sensors vs.\ mixed masks & Does cross-sensor prediction help on unseen drivers?\\
LIMU-BERT and WaveFM & How does the method compare with established pretraining designs?\\
\bottomrule
\end{tabular}
\end{table}

\textbf{Primary analysis.} At 10\% of training labels, compare full adaptation with training from scratch using paired driver-level mean absolute error (MAE). Report raw pretraining alongside it. Fix the downstream update count and validation opportunities, then repeat with equal epochs. Report pretraining cost separately. Average seeds within driver and resample drivers for uncertainty when the number of drivers permits. Show individual differences for small cohorts.

\textbf{External validity.} Repeat with unseen devices and routes. UAH-DriveSet~\cite{romera2016uah} provides a possible separate behavior classification study. Its 10 Hz acceleration series cannot recover 100 Hz motion or supply the paired streams and continuous expert ratings required here.

\section{Synthetic pilot and limitations}
We exercised the complete pipeline on a generated regression problem. A hidden scalar $y$ drawn uniformly from 0 to 100 determines sinusoidal amplitude $0.2+y/100$. Three channels share this motion with different gains or delays. A fourth contains a nuisance 20 Hz sinusoid. Independent Gaussian noise has standard deviation 0.15. Each simulated trip has two 512-sample windows. The source archive contains 80 trips without labels. The target archive has 100 training, 10 validation and 30 test trips. Group IDs test split mechanics and introduce no real driver variation.

We used a width-32, one-block encoder, batch size eight and AdamW at $10^{-3}$. Pretraining lasted three epochs. Each of six downstream rounds used eight updates from training trips sampled with replacement. Validation MAE selected the checkpoint. We repeated the complete comparison with six ordinary epochs. Each schedule comprises three seeds, five budgets, three initializations and two adaptation modes.

\begin{table}[htbp]\centering\small
\caption{Synthetic test MAE under fixed updates, averaged over seeds 17--19. Lower is better. Each learned model also uses ten validation labels.}\label{tab:fixed}
\begin{tabular}{@{}lrrrrr@{}}
\toprule
Training trips & 1 & 5 & 10 & 25 & 100\\
\midrule
Training median &28.38&26.93&27.48&28.81&27.97\\
Frozen random &28.35&28.32&28.55&28.74&28.80\\
Frozen raw &27.68&27.50&27.69&28.07&28.02\\
Frozen wavelet &27.98&27.84&28.03&28.37&28.40\\
\midrule
Supervised from scratch &28.31&26.02&26.10&23.91&13.79\\
Raw, full adaptation &28.49&25.93&25.58&23.52&12.12\\
Wavelet, full adaptation &28.74&26.48&25.99&24.08&12.48\\
\bottomrule
\end{tabular}\par
\end{table}
\subsection{How does the comparison change with the label budget?}
At ten rated training trips, the wavelet model improved on supervised training from scratch by 0.11 points under fixed updates and 0.35 under fixed epochs. With one or 25 rated trips, the mean error favored training from scratch under both schedules. With five or 100 ratings, the direction depended on the schedule. Raw reconstruction achieved lower mean error than the wavelet model at every tested budget under both schedules.

\begin{table}[htbp]\centering\small
\caption{Paired improvement in synthetic test MAE after full fine-tuning. Positive values favor wavelet pretraining. Each entry subtracts wavelet MAE from scratch MAE before rounding. Wins count seeds with lower wavelet error.}\label{tab:paired}
\begin{tabular}{rrrrr}
\toprule
&\multicolumn{2}{c}{Fixed updates}&\multicolumn{2}{c}{Fixed epochs}\\
\cmidrule(lr){2-3}\cmidrule(lr){4-5}
Training trips & Mean gain & Wins & Mean gain & Wins\\
\midrule
1 & $-0.43$ & 1/3 & $-0.18$ & 1/3\\
5 & $-0.46$ & 1/3 & $+0.07$ & 1/3\\
10 & $+0.11$ & 2/3 & $+0.35$ & 2/3\\
25 & $-0.16$ & 1/3 & $-0.28$ & 1/3\\
100 & $+1.31$ & 2/3 & $-0.13$ & 2/3\\
\bottomrule
\end{tabular}
\end{table}

At ten training labels, the paired gains under fixed updates were $+0.31$, $-0.93$ and $+0.95$. The small average gain therefore hides variability across runs. Seeds change both the choice of rated trips and the initialization. All runs share a single generated corpus and test split. These repetitions cannot establish how the method generalizes to a population of drivers.

\subsection{Limits of the proxy task}
The synthetic label controls the amplitude of an oscillation. The generator lacks vehicle-specific dynamics, genuine driver variation, road context and disagreement between experts. In addition, the ten validation ratings exceed the training budget in the two smallest settings. The results describe optimization on a proxy and provide no estimate of real annotation savings. The frozen probes show little improvement with more ratings, so this pilot also provides weak evidence for the quality of the frozen features.

\section{Conclusion}
The proposed framework learns a reusable feature extractor from unrated smartphone recordings. A small supervised head then maps those features to a human-defined assessment. The pilot supports neither a general advantage nor a general disadvantage for wavelet pretraining at low label counts. The decisive test is whether the method reaches a prespecified error on unseen drivers with fewer expert reviews than supervised training from scratch. Comparing against raw pretraining separately isolates the value of the multiscale prediction target.

\appendix
\section{Controls and reproducibility}
\textbf{Why use multiscale coefficients?} If $W$ is orthogonal and $e$ is a raw prediction residual, then $\|We\|^2=e^\top W^\top We=\|e\|^2$. A simple change of basis cannot by itself imply an improvement. Our decoder directly predicts standardized coefficients, the loss averages within each band, and the proposed prior attenuates two bands. For a shared implied signal prediction, each raw coefficient error carries weight proportional to $\lambda_b/(n_b s_{bc}^2)$, where $s_{bc}$ is the floored source standard deviation. Inspect these effective weights because a quiet high-frequency channel may be amplified.

\textbf{Target support.} Let $H$ select hidden samples and $Q$ select corresponding coefficients. Equality of $\|QWe\|^2$ and $\|He\|^2$ for all residuals requires $W^\top QW=H$, by equality of the quadratic forms. For square orthogonal $W$ this is equivalent to $QW=WH$. A block-diagonal transform operating on complete hidden patches meets this condition when each selected patch contributes all of its coefficients. A full-window long filter with nominal index assignment may violate it. This motivates the patch-local design.

\textbf{Reproduction.} The accompanying project includes a generator with seed 42, two full result files, an encoder-only checkpoint interface, feature export and a supervised scoring command. The implementation tests target support under visible-sample perturbation, exclusion of held-out drivers, trainable parameter groups, and agreement between saved and reloaded predictions. Training was exercised on CPU with PyTorch 2.6.0 and NumPy 2.2.2. The external baselines and driver-level uncertainty analysis are prospective.
\begingroup\small\setlength{\parskip}{1pt}

\endgroup
\end{document}